%% file: main.tex
\documentclass[11pt]{article}
\input{header}

\author{
    Anupam Gupta\thanks{Department of Computer Science, New York University. Supported in part by NSF awards CCF-2422926 and CCF-2608359.}
    \and Viswanath Nagarajan\thanks{Department of Industrial and Operations Engineering, University of Michigan. Research supported in part by NSF grants CCF-2418495 and CMMI-2619166.}
    \and Rayen Tan\footnotemark[2]
    \and Zhengjia Zhuo\footnotemark[2]
}

\title{Semi-Bandit Learning for \kofn\ Sequential Testing}

\begin{document}

\maketitle

\begin{abstract}
    The \kofn\ testing problem is a fundamental stochastic optimization problem, where one performs costly tests sequentially in order to determine whether at least \(k\) out of \(n\) tests pass.
    The outcome (pass/fail) of each test is initially unknown, but the pass probabilities \(\{p_i\}_{i=1}^n\) are known.
    There is an elegant exact algorithm for this problem that minimizes expected testing cost.
    However, an important drawback of this model (and stochastic optimization more generally) is that it requires precise knowledge of the probabilities.
    We address this issue through the lens of online learning, where an algorithm interacts repeatedly with a \kofn\ instance with unknown probabilities.
    The goal is to simultaneously learn the probabilities and converge to an optimal \kofn\ policy.
    In each round, the online algorithm implements a \kofn\ policy and only observes the outcomes of the tests which were performed (i.e., semi-bandit feedback).
    While a recent line of work addresses semi-bandit learning in stochastic optimization, they are restricted to problems satisfying a ``monotonicity'' property, which does not hold for \kofn.
    Our main result is a polynomial-time learning algorithm for \kofn\ testing that achieves \(\widetilde\Theta(C \sqrt{nT})\) regret, where \(T\) is the number of rounds and \(C\) is the total cost of all tests.

\end{abstract}

\section{Introduction}

The \kofn\ testing problem is a classical stochastic problem originating from quality engineering, where the goal is to diagnose a system with tests; see \citealp{moretDecisionTreesDiagrams1982, ben-dovOptimalTestingProcedures1981}.
A total of \(n\) independent tests can be conducted on a system and each test either passes or fails.
For each test \(i\in [n]:=\{1,2, \dots, n\}\), it costs \(c_i\) to perform it, and there is a known probability \(p_i\) that test \(i\) passes.
The system is deemed working if at least \(k\) out of \(n\) tests pass (otherwise it is faulty).
In order to minimize testing costs, we are interested in a policy that performs tests sequentially, choosing the next test to perform based on the outcomes of all previous tests.
There is an elegant exact algorithm that finds a policy of minimum expected cost, due independently to \citet{salloumOptimumTestingAlgorithm1984} and \citet{ben-dovOptimalTestingProcedures1981}.
See also \cite{halpernTechnicalNoteFault1974} for some earlier work on special cases.

In this paper, we consider the more realistic situation where the test probabilities are \emph{unknown}.
Consider for example, the manufacturing process of a new product (e.g., a multi-core processor, a battery pack, or a sensor array).
In order to meet quality guarantees, each unit of the product must be tested.
The product passes the quality check if it passes at least \(k\) out of \(n\) independent tests.
In the absence of historical data (because this is a new product), the test probabilities \(p_i\) are unknown.
We are interested in repeatedly solving a \kofn\ instance, where each round corresponds to testing a new unit.
The goal is to learn the test probabilities well enough to converge to the optimal \kofn\ policy, while minimizing the average per-round testing cost.
Note that after testing each product unit, we only observe the outcomes of those tests which were actually performed on that unit: this setting is known as \emph{semi-bandit} feedback.

In fact, the issue of handling unknown distributions is of interest more broadly in stochastic optimization.
Indeed, a recent line of work has addressed precisely this question, resulting in computationally efficient learning algorithms for a class of ``monotone'' stochastic problems.
However, the \kofn\ problem does not satisfy this monotonicity condition and was therefore out of reach of prior techniques.
Our main result is the first efficient (polynomial-time) semi-bandit learning algorithm for \kofn\ testing that achieves \(\widetilde O(C \sqrt{nT})\) regret.
Here, \(T\) is the number of rounds, \(n\) is the number of available tests and \(C\) is the total cost of all tests.
We also prove a matching \(\Omega(C\min\{\sqrt{nT},T\})\) lower bound for any online algorithm, which is tight up to logarithmic factors.

\subsection{Problem Definition}

An instance of \kofn\ testing consists of \(n\) tests.
The outcome of each test \(i \in [n]\) is a Bernoulli random variable (r.v.) \(X_i\sim \bern (p_i)\), where \(X_i = 1\) if the test passes and \(X_i = 0\) otherwise.
The outcomes are independent, so \(\vec X=(X_1,\dots,X_n)\sim\bern(p_1)\times\cdots\times\bern(p_n)\).
We use \(\vec p=(p_1,\dots,p_n)\in[0,1]^n\) for the vector of probabilities.
The test outcomes are initially unknown, and it costs \(c_i\ge 0\) to perform any test \(i\in[n]\); let \(C \coloneq \sum_i c_i\) be the sum of costs.
For any \(i\) we use the term ``probe \(i\)'' to represent performing test \(i\) after which we observe \(X_i\).

The \kofn\ instance also specifies a threshold \(k \in \{0, 1, \dots, n\}\).
The system passes if and only if at least \(k\) of the \(n\) tests pass.
We use \(\psi\) to encode the system state, where \(\psi(\vec X) \coloneq \mathds{1}\{\sum_{i=1}^n X_i \ge k\}\), so that \(\psi = 1\) when the system passes and \(\psi = 0\) otherwise.
If a subset \(S \subseteq [n]\) has been probed:
\begin{itemize}
    \item observing \(k\) ones (i.e., \(\sum_{i\in S} X_i \ge k\)) suffices to conclude that \(\psi(\vec X) = 1\).
    \item observing \(n - k + 1\) zeros (i.e., \(\sum_{i\in S} (1-X_i) \ge n-k+1\)) suffices to conclude that \(\psi(\vec X) = 0\).
\end{itemize}
In either of these cases we can stop testing as \(\psi(\vec X)\) is determined.
We refer to these two conditions as the \emph{stopping criteria}.

A solution to \kofn\ corresponds to a \emph{policy} that chooses the next test to probe based on the outcome of all prior tests.
We can visualize a policy as a decision tree, where each node \(v\) prescribes some test \(i\in[n]\), and the branches out of \(v\) correspond to the outcomes \(X_i = 0\) or \(X_i = 1\).
Leaf nodes in this decision tree correspond to achieving either stopping criteria, and each leaf records the value \(\psi\).
For any policy \(\pi\), let \(S(\pi, \vec x)\) denote the set of tests policy \(\pi\) probes under realization \(\vec x\); then the cost of policy \(\pi\) under realization \(\vec{x}\) is \(C(\pi,\vec{x}) \coloneq \sum_{i\in S(\pi,\vec x)} c_i\).
Our goal is to minimize the expected cost, i.e., \(\E_{\vec{X}\sim \vec{p}}[C(\pi,\vec{X})]\).
We let \(\pi^*\) denote the optimal adaptive policy and let \(\OPT \coloneq \E_{\vec p}[C(\pi^*, \vec X)]\) denote the optimal value.

\paragraph{Online Learning Setting.}
We are interested in the setting where the probabilities \(\vec p\) are unknown, and we need to solve the (unknown) \kofn\ instance repeatedly over \(T\) rounds.
In each round \(t \in [T]\), the algorithm chooses a policy \(\pi^t\) based on observations from prior rounds \(\{1, 2, \dots, t-1\}\).
Then, policy \(\pi^t\) is run on an independent sample \(\vec X^t\), drawn from the true (unknown) distribution \(\vec p\), incurring a single round ``regret'' of \(C(\pi^t,\vec X^t) - \OPT\).
Moreover, the algorithm observes the outcomes of all the tests \(S(\pi^t, \vec X^t)\) that were performed in this round--- this is known as \emph{semi-bandit} feedback.
Note that the algorithm does not observe the outcome of any test that was not performed on \(\vec X^t\), which makes this setting more restrictive (and realistic) than ``full feedback''.
Our goal is to minimize the total (or average) regret:
\[
    R(T)\coloneq\sum_{t=1}^T\E[C(\pi^t,\vec X^t)]-T\cdot\OPT.
\]

\subsection{Results and Techniques}
Our main result is:
\begin{theorem}\label{thm:adap}
    There is a polynomial-time semi-bandit learning algorithm for \kofn\ testing with unknown probabilities that has \(O(C \sqrt{nT\log(nT)})\) regret.
\end{theorem}
Previously, such a regret bound was only known under \emph{full feedback}, where in each round the online algorithm receives a sample of every test (even those that were not performed by the chosen policy); this relies on a sample complexity result from \citet{guoGeneralizingComplexHypotheses2021}.
For the more realistic semi-bandit feedback, only a regret bound of \(\widetilde O(C(nT)^{2/3})\) could be obtained (e.g., via an explore-then-commit reduction from these sample complexity bounds).
Although there are near-optimal regret bounds known for the class of \emph{monotone} stochastic problems \citep{ghugeSemibanditLearningMonotone2026}, they do not imply anything for \kofn\ because this problem is not stochastically monotone (increasing all probabilities can either increase or decrease the optimal \kofn\ cost).

Our algorithm builds on the classic optimal policy for \kofn\ testing with \emph{known} probabilities.
This policy uses two greedy lists: \(L^*_1\) that orders tests in increasing \(\frac{c_i}{p_i}\) order and \(L^*_0\) that orders tests in increasing \(\frac{c_i}{1-p_i}\) order.
The \(L^*_1\) (resp.\@ \(L^*_0\)) list corresponds to an optimal policy for the simpler problem of finding \(k\) ones (resp.\@ \(n-k+1\) zeros).
The \kofn\ optimal policy iteratively performs any test in the intersection of the \(k\)-prefix of \(L^*_1\) and \((n-k+1)\)-prefix of \(L^*_0\); so this is called the \emph{two-list} policy.
In the online setting, we do not know the probabilities \(p_i\), so we cannot construct the optimal lists \(L^*_0\) and \(L^*_1\).
Instead, we use the empirical probabilities \(\hat p_i\) (based on prior observations) and an ``optimistic'' approach.
Specifically, we maintain a lower bound \(\ell_i=\hat p_i-\varepsilon_i\) and upper bound \(u_i=\hat p_i +\varepsilon_i\) around each empirical probability, where the ``width'' \(\varepsilon_i\) is chosen to ensure suitable concentration bounds.
Then, we construct list \(L_1\) (resp.\@ \(L_0\)) in increasing order of \(\frac{c_i}{u_i}\) (resp.\@ \(\frac{c_i}{1-\ell_i}\)), and apply the two-list policy using these two lists (instead of \(L^*_0\) and \(L^*_1\)).

\paragraph{Analysis via Outcome-Dependent Costs.}
The main challenge in analyzing this algorithm is that the two lists \(L_0\) and \(L_1\) used in our online policy \(\calA\) are not constructed from the same probabilities: \(L_0\) uses \(\vec\ell\) whereas \(L_1\) uses \(\vec u\).
A natural attempt is to decompose the regret into the two \emph{monotone} verification subproblems corresponding to \(L_1\) (finding \(k\) ones) and \(L_0\) (finding \(n-k+1\) zeros) and apply prior ``stability bounds'' to each list separately.
However, this approach fails under semi-bandit feedback: the probing probability of a test \(i\) under \(L_1\) or \(L_0\) alone can be arbitrarily larger than its probing probability under the interleaved two-list policy \(\calA\) (see Example~\ref{eg:L1-A-eg}), so errors on \(L_1\) and \(L_0\) cannot be charged to the tests actually observed by \(\calA\).

In order to reconcile the two lists directly, we introduce a generalization of \kofn\ with ``outcome-dependent'' costs, where the cost incurred by any test depends on the final outcome (\(\psi(\vec X)=0\) or \(\psi(\vec X)=1\)).
We first observe that the analysis for the usual \kofn\ problem from \citet{ben-dovOptimalTestingProcedures1981} extends directly to the version with the new (outcome-dependent) costs, where the two lists (for \(\psi=1\) and \(\psi=0\)) order tests based on the outcome-dependent costs.
We choose the new costs so that the list for \(\psi=1\) (resp.\@ \(\psi=0\)) is precisely \(L_1\) (resp.\@ \(L_0\)).
Our choice satisfies ``cost monotonicity'', i.e., the new costs for test \(i\) are at most \(c_i\).
This allows us to upper bound the outcome-dependent cost of policy \(\calA\) by \(\OPT\).

Finally, we need to upper bound the gap between the original cost and outcome-dependent cost of our policy \(\calA\).
Using a decision tree view of the two-list policy \(\calA\) and its structural properties, we obtain a bound that depends on the probing probability of any \(i\) and its width \(\varepsilon_i\) (see Lemma~\ref{lem:one-round-regret}).
This can be seen as a cost-variant of the ``stability lemma'' that was a key technique in the previous semi-bandit algorithms \citep{ghugeSemibanditLearningMonotone2026}.

\paragraph{Matching Lower Bound.}
We complement Theorem~\ref{thm:adap} by showing:
\begin{theorem}\label{thm:lb}
    Any semi-bandit learning algorithm for \(1\)-of-\(n\) testing has \(\Omega \left(C \min\{\sqrt{nT}, T\}\right)\) regret.
\end{theorem}
Notably, this result does not follow from a direct reduction from \(n\)-armed bandits with a single unknown ``high'' test.
Under semi-bandit feedback, each round may reveal up to \(n\) tests in parallel: so, misplacing a single high test yields a bound of only \(\Omega(C\sqrt{T/n})\), which is off by a factor of \(n\).
Instead, our construction uses an unknown subset of \(\Theta(n)\) high tests to avoid this loss.
We note that this lower bound distinguishes \kofn\ learning from other stochastic problems such as prophet inequality, for which essentially ``independent of \(n\)'' regret bounds of \(\widetilde O(\sqrt{T})\) are known \citep{Jin2024,Wang2026Prophet}.

\subsection{Related Work}
The \kofn\ sequential testing problem has been studied extensively in the (classic) setting of known probabilities.
\cite{mittenAnalyticSolutionLeast1960} obtained an optimal solution for ``series systems'' which is the \(k=n\) special case.
\cite{butterworthReliabilityFaultTestingModels1972} and \cite{halpernTechnicalNoteFault1974} obtained optimal solutions for some other special cases of \kofn.
The optimal ``two-list'' policy for the general \kofn\ problem was obtained independently by \cite{ben-dovOptimalTestingProcedures1981,salloumOptimumTestingAlgorithm1984,ChangShiFuchs1990}.
More recent work has focused on the special class of ``nonadaptive'' policies that are easier to implement in practice.
\citet{gkenosisStochasticBooleanFunction2022} obtained a \(2\)-approximate nonadaptive policy and \citet{nielsenNonadaptiveEvaluationKofn2025} obtained a polynomial-time approximation scheme for unit-costs.

\citet{ghugeSemibanditLearningMonotone2026} obtained a general framework for semi-bandit learning of a class of ``monotone'' stochastic problems, where any offline approximation algorithm (with known distributions) can be converted into an online algorithm with (approximate) regret \(\widetilde O(n\sqrt{T})\).
Recent work by \cite{HuGhuge26} and \cite{ZN26} improved these regret bounds to \(\widetilde O(\sqrt{nT})\).
These results rely crucially on monotonicity, which requires the optimal cost to uniformly increase (or decrease) when the probability distribution gets larger in the stochastic-dominance partial order.
This approach is not applicable to \kofn\ testing as it is not monotone.

Under full feedback (where a sample from \emph{every} random variable is obtained, irrespective of the policy), \cite{guoGeneralizingComplexHypotheses2021} obtained nearly tight regret bounds for any stochastic problem: this relies on a standard connection between sample-complexity and full-feedback regret bounds.
However, this approach does not work in our setting of semi-bandit feedback.

\cite{tanDistributionallyRobustKofn2026} investigate a different distributionally-robust approach to handling uncertain probabilities in \kofn\ testing.
This is a single-period model where we are given an ``uncertainty set'' containing the true probabilities, and the goal is to find a policy that minimizes the worst-case expected cost over this uncertainty set.
In contrast, the learning setting involves repeatedly solving a \kofn\ instance with unknown probabilities.
The algorithms and techniques in these two settings are very different.

\paragraph{Note on Concurrent Work.}
We recently became aware of an independent work by \citet{haradaMonotonicityStochasticOnline2026} that obtains learning algorithms for any (non-monotone) stochastic problem with regret \(\widetilde O(\sqrt{ST})\) where \(S\) is a complexity measure of their stochastic-dynamic-program.
While their general result is computationally inefficient, they state that it can be implemented in polynomial time for \kofn\ testing, in which case the parameter \(S\) is also bounded by \(n\); so this results in the same regret bound as Theorem~\ref{thm:adap}.
We note that our proof, via outcome-dependent costs, is more direct and self-contained.
We also provide a matching regret lower bound for \kofn.

\section{Online Learning for \kofnpdf}

In this section, we prove Theorem~\ref{thm:adap}.
In each round, the online algorithm maintains an empirical estimate \(\hat p_i\) for each test \(i\in [n]\).
The algorithm shifts the estimate \(\hat p_i\) in \emph{two} directions: to obtain a lower bound \(\ell_i\) and an upper bound \(u_i\).
We will choose the ``width'' \(u_i-\ell_i\) to ensure \(\vec{\ell}\le \vec{p} \le \vec{u}\) with high probability.
Then, we construct two lists \(L_1\) (resp.\@ \(L_0\)) that aim to find \(k\) ones (resp.\@ \(n-k+1\) zeros) at low cost assuming probabilities \(\vec u\) (resp.\@ \(\vec \ell\)).
List \(L_1\) (resp.\@ \(L_0\)) is by increasing order of \(\frac{c_i}{u_i}\) (resp.\@ \(\frac{c_i}{1-\ell_i}\)).
Finally, we apply the two-list intersection policy using \(L_1\) and \(L_0\).

This section is organized as follows.
First, we formally describe the two-list optimal policy for \kofn\ with known probabilities in \S\ref{subsec:two-list} from \citet{ben-dovOptimalTestingProcedures1981}, and state some useful (known) properties.
Next, we introduce the \kofn\ problem with outcome-dependent costs in \S\ref{subsec:o-cost} and show that the two-list policy remains optimal for this new problem; we also define the outcome-dependent costs that correspond exactly to the lists \(L_1\) and \(L_0\) used by the online algorithm.
This allows us to relate the outcome-dependent cost of the online policy to \(\OPT\).
Then, in \S\ref{subsec:dec-tree} we bound the gap between the original cost and outcome-dependent cost of the online policy (which is our main technical result).
Finally, \S\ref{subsec:regret} analyzes the overall regret bound.

\paragraph{Non-monotonicity of \kofnpdf\ Testing.}
We first show that \kofn\ is not stochastically monotone; so we need techniques that go beyond those in \citet{ghugeSemibanditLearningMonotone2026}.
Let \(\OPT(\vec p)\) denote the optimal expected cost for an instance with probabilities \(\vec p\); all other parameters \(n,k,\vec{c}\) are held fixed.
Then, the problem is up (resp.\@ down) monotone if \(\OPT(\vec h) \le \OPT(\vec p)\) (resp.\@ \(\OPT(\vec h) \ge \OPT(\vec p)\)) whenever \(\vec p \le \vec h\).
Consider the \(2\)-of-\(3\) instance with \(c_i = 1\) and \(p_i = p\) for \(i \in \{1,2,3\}\) and \(p \in [0, 1]\).
Since all tests are identical, the optimal policy just performs tests in the order \((1, 2, 3)\) till the stopping criteria is met.
So,
\[
    \OPT(p,p,p) = 2+\Pr_{\vec p}[X_1\ne X_2] = 2+2p(1-p).
\]
Note that \(\OPT(0,0,0) = \OPT(1,1,1) =2\), whereas \(\OPT(\tfrac12,\tfrac12,\tfrac12) =\tfrac52\).
This rules out both up-monotonicity and down-monotonicity.

\subsection{Two-List Policies}\label{subsec:two-list}

Our result crucially uses the \emph{optimal} \kofn\ policy (with known probabilities) from \citet{ben-dovOptimalTestingProcedures1981}.
We first introduce the class of two-list policies in its general form (where the permutations need not be greedy).
We overload notation and use \(L\) to denote both a permutation and the corresponding policy that probes tests in the order of \(L\) until the stopping criteria is met.
Below, for a permutation \(L\), let \(L[j]\) denote the set of the first \(j\) tests in \(L\).

A two-list policy is specified by two permutations \(L_0\) and \(L_1\).
It then probes some test \(i\) in the intersection of \(L_1[k]\) and \(L_0[n-k+1]\).
If \(x_i = 1\), then we obtain a \((k-1)\)-of-\((n-1)\) instance.
Otherwise, we get a \(k\)-of-\((n-1)\) instance.
In both cases, we will continue recursively.
Formally, we give an iterative implementation of this policy in \cref{alg:two-list}.

\begin{algorithm}[ht]
    \caption{Two-list policy \(\calA(L_0,L_1,n,k)\)}
    \label{alg:two-list}
    \begin{algorithmic}[1]
        \State Unprobed tests \(U\gets[n]\); number of observed ones \(a\gets0\)
        \State Pointers \(j_1\gets k\), \(j_0\gets n-k+1\)
        \While{\(a<k\le a+\abs U\)} \Comment{\emph{stopping criterion is not met}}
        \State \label{item:select-component}Probe any \(i\in L_1[j_1]\cap L_0[j_0]\cap U\), and update unprobed tests \(U\gets U\setminus\{i\}\)
        \State \algorithmicif\ \(x_i=1\) \algorithmicthen\ \(a\gets a+1\); \(j_0\gets j_0+1\) \Comment{\emph{\(L_0\) prefix increases}}
        \State \algorithmicif\ \(x_i=0\) \algorithmicthen\ \(a\gets a+0\); \(j_1\gets j_1+1\) \Comment{\emph{\(L_1\) prefix increases}}

        \EndWhile
        \State \algorithmicif\ \(a=k\) \algorithmicthen\ \Return \(\psi=1\) \Comment{\emph{we have observed \(k\) ones}}
        \State \algorithmicelse\ \Return \(\psi=0\) \Comment{\emph{we have observed \(n-k+1\) zeros}}
    \end{algorithmic}
\end{algorithm}

At any point in this policy, \(n-|U|\) is the number of probed tests, \(a\) is the number of ones observed and \(n-|U|-a\) is the number of zeros observed.
Note that the while loop terminates when we have seen \(k\) ones (i.e., \(a=k\)) or \(n-k+1\) zeros (i.e., \(a + |U| = k-1\)).

\begin{figure}[ht]
    \centering
    \begin{tikzpicture}[x=0.9cm,y=0.9cm,font=\small]
        \newcommand{\tlcell}[3]{\draw (#1,#2) rectangle ++(1,1);
        \node at ({#1+0.5},{#2+0.5}) {#3};}

        \tlcell{0}{2}{\(2\)}
        \tlcell{1}{2}{\(1\)}
        \tlcell{2}{2}{\(5\)}
        \tlcell{3}{2}{\(4\)}
        \tlcell{4}{2}{\(6\)}
        \tlcell{5}{2}{\(3\)}

        \tlcell{0}{0}{\(4\)}
        \tlcell{1}{0}{\(3\)}
        \tlcell{2}{0}{\(6\)}
        \tlcell{3}{0}{\(1\)}
        \tlcell{4}{0}{\(2\)}
        \tlcell{5}{0}{\(5\)}

        \draw[very thick] (1,2) rectangle ++(1,1);
        \draw[very thick] (3,0) rectangle ++(1,1);
        \draw[-latex,thick] (1.5,1.3) node[left] {\(i\)} -- (1.5,1.95);
        \draw[-latex,thick] (3.5,-0.7) node[left] {\(i\)} -- (3.5,-0.05);

        \draw[dashed,very thick] (3,1.85) -- (3,3.35);
        \draw[dashed,very thick] (4,-0.35) -- (4,1.25);

        \node[left] at (0,2.5) {\(L_1\)};
        \node[left] at (0,0.5) {\(L_0\)};
    \end{tikzpicture}
    \caption{First step of the two-list policy with \(n=6\) and \(k=3\).
    The tests to the left of the dotted lines form \(L_1[k]\) and \(L_0[n-k+1]\).}
    \label{fig:two-list}
\end{figure}
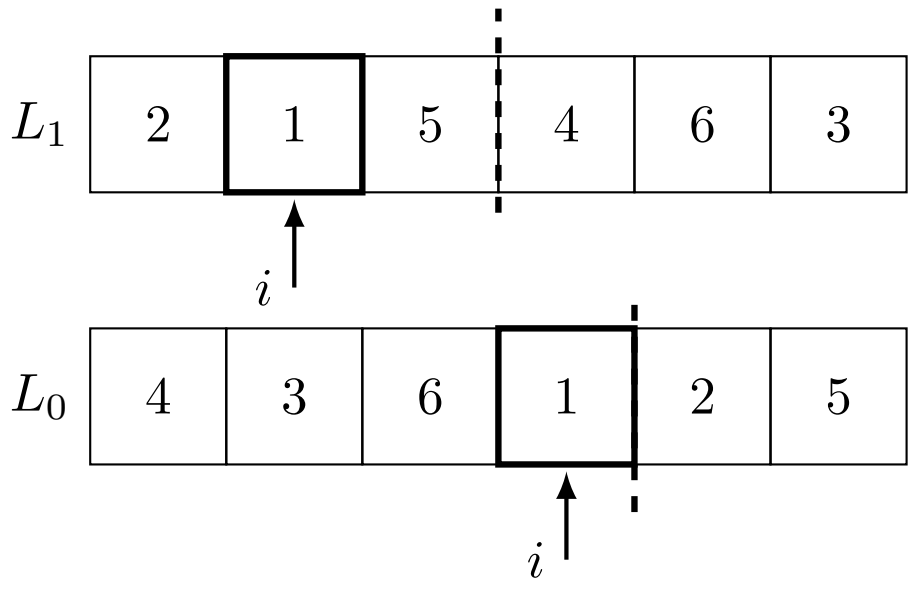

For any realization \(\vec{x}\), we use \(S(\calA, \vec{x})\subseteq [n]\) to denote the tests probed by the two-list policy \(\calA\) under \(\vec{x}\).
Similarly, \(S(L_0, \vec{x})\) and \(S(L_1, \vec{x})\) denote the probed tests by the nonadaptive policies \(L_0\) and \(L_1\) under realization \(\vec{x}\).
Below, we use the shorthand \(\kb=n-k+1\).
Note that the stopping criteria is observing \(k\) ones (in which case \(\psi=1\)) or \(\kb\) zeros (in which case \(\psi=0\)).

The following lemma from \citet[Lemma~1]{ben-dovOptimalTestingProcedures1981} holds for any two permutations \(L_0,L_1\).

\begin{lemma}\label{lem:realized-decomposition}
    Let \(\calA\) be a two-list policy constructed from \(L_0\) and \(L_1\).
    For every realization \(\vec{x}\): \leavevmode
    \begin{itemize}
        \item If \(\psi(\vec{x})=1\) and \(\calA\) observes \(k\) tests with outcome \(1\) and \(r\) tests with outcome \(0\), then \(S(\calA,\vec{x})\) is precisely the first \(k+r\) tests in \(L_1\), which is also \(S(L_1,\vec{x})\).
        \item If \(\psi(\vec{x})=0\) and \(\calA\) observes \(\kb\) tests with outcome \(0\) and \(r\) tests with outcome \(1\), then \(S(\calA,\vec{x})\) is precisely the first \(\kb+r\) tests in \(L_0\), which is also \(S(L_0,\vec{x})\).
    \end{itemize}
    Consequently, for every cost vector \(\vec{c}\) and \(b\in\{0,1\}\),
    \[
        C(\calA,\vec{x})=C(L_b,\vec{x})
        \qquad\text{whenever }\psi(\vec{x})=b.
    \]
\end{lemma}

The next lemma, from \citet[Lemma~2]{ben-dovOptimalTestingProcedures1981}, relies on the greedy choice of the permutations \(L_0,L_1\) and shows that \(L_1\) (resp.\@ \(L_0\)) is optimal conditioned on \(\psi=1\) (resp.\@ \(\psi=0\)).

\begin{lemma}\label{lem:greedy-optimal}
    Consider a \kofn\ instance \((n,k,\vec{p},\vec{c})\).
    Let \(L_1\) order tests by nondecreasing \(c_i/p_i\), and let \(L_0\) order tests by nondecreasing \(c_i/(1-p_i)\).
    Then, for every feasible adaptive policy \(\pi\),
    \begin{align*}
        \E_{\vec{p}}[C(L_1,\vec{X})\mid\psi(\vec{X})=1]
        &\le
        \E_{\vec{p}}[C(\pi,\vec{X})\mid\psi(\vec{X})=1],\\
        \E_{\vec{p}}[C(L_0,\vec{X})\mid\psi(\vec{X})=0]
        &\le
        \E_{\vec{p}}[C(\pi,\vec{X})\mid\psi(\vec{X})=0].
    \end{align*}
\end{lemma}

\paragraph{Strawman Analysis.}
In order to highlight the technical challenges in proving Theorem~\ref{thm:adap}, we first present a tempting (but eventually incorrect) analysis for \(\mathrm{poly}(n)\sqrt{T}\) regret.
Let the optimal \kofn\ policy be given by lists \(L^*_1\) (that orders by increasing \(\frac{c_i}{p_i}\)) and \(L^*_0\) (that orders by increasing \(\frac{c_i}{1-p_i}\)).
Recall that the online algorithm uses lists \(L_1\) and \(L_0\) that use the shifted probabilities \(\vec u\) and \(\vec\ell\) respectively (instead of \(\vec p\)).
Let \(\calA\) (resp.\@ \(\pi^*\)) denote the two-list policy with \(L_1\) and \(L_0\) (resp.\@ \(L_1^*\) and \(L_0^*\)), which is used by the algorithm (resp.\@ the optimum).
By Lemma~\ref{lem:realized-decomposition},
\[
    \E_{\vec p}[C(\calA,\vec X)] = \E_{\vec p}\left[ \one_{\psi=1} \cdot C(L_1,\vec X) \,+\, \one_{\psi=0} \cdot C(L_0,\vec X)\right],
\]
\[
    \E_{\vec p}[C(\pi^*,\vec X)] = \E_{\vec p}\left[ \one_{\psi=1} \cdot C(L_1^*,\vec X) \,+\, \one_{\psi=0} \cdot C(L_0^*,\vec X)\right].
\]
We now use the fact that the ``1-verification'' problem, where the goal is to find \(k\) ones (or perform all tests) at minimum expected cost is stochastically monotone.
Moreover, \(L^*_1\) (resp.\@ \(L_1\)) is the optimal 1-verification policy for probabilities \(\vec p\) (resp.\@ \(\vec u\)).
So, \(\E_{\vec u} [ C(L_1,\vec X)] \le \E_{\vec p} [ C(L_1^*,\vec X)]\).
Similarly, using monotonicity of the ``0-verification'' problem, where the goal is to find \(n-k+1\) zeros (or perform all tests), \(\E_{\vec \ell} [ C(L_0,\vec X)] \le \E_{\vec p} [ C(L_0^*,\vec X)]\).
So, the one-round regret
\begin{align}
    & \E_{\vec p}[C(\calA,\vec X)] - \E_{\vec p}[C(\pi^*,\vec X)] = \E_{\vec p} [ C(L_1,\vec X)] +\E_{\vec p} [ C(L_0,\vec X)] -\E_{\vec u} [ C(L_1,\vec X)] - \E_{\vec \ell} [ C(L_0,\vec X)] \notag \\
    & = \left( \E_{\vec p} [ C(L_1,\vec X)] - \E_{\vec u} [ C(L_1,\vec X)] \right) + \left( \E_{\vec p} [ C(L_0,\vec X)] - \E_{\vec \ell} [ C(L_0,\vec X)] \right).\label{eq:strawman}
\end{align}
Now, we can use the stability lemma from \citet{ghugeSemibanditLearningMonotone2026} on policy \(L_1\) (with distributions \(\vec u\) and \(\vec p\)) to bound \(\E_{\vec p} [ C(L_1,\vec X)] - \E_{\vec u} [ C(L_1,\vec X)] \lesssim \sum_{i=1}^n Q_i(L_1)\cdot |u_i-p_i|\), where \(Q_i(L_1)\) is the probability that \(i\) is probed by policy \(L_1\).
Similarly, using the stability lemma on policy \(L_0\) yields \(\E_{\vec p} [ C(L_0,\vec X)] - \E_{\vec \ell} [ C(L_0,\vec X)] \lesssim \sum_{i=1}^n Q_i(L_0)\cdot |\ell_i-p_i|\).
Combining these with \eqref{eq:strawman},
\[
    \mbox{one-round regret } \lesssim \sum_{i=1}^n \left( Q_i(L_1)\cdot |u_i-p_i| + Q_i(L_0)\cdot |\ell_i-p_i| \right) \le \sum_{i=1}^n Q_i(\calA)\cdot \left( |u_i-p_i| + |\ell_i-p_i| \right),
\]
where the last inequality is based on the two-list policy \(\calA\) ``interleaving'' lists \(L_1\) and \(L_0\).
Having obtained this result, the analysis from \cite{ghugeSemibanditLearningMonotone2026} can be re-used to bound the cumulative \(T\)-round regret by \(\widetilde O(n\sqrt{T})\).

The flaw in this strawman approach is in the last step connecting \(Q_i(L_1)\) and \(Q_i(L_0)\) to \(Q_i(\calA)\).
It is not true that \(Q_i(L_1) \le Q_i(\calA)\); similar issue for \(L_0\).
In fact, this inequality goes in the opposite direction and there are instances with \(Q_i(L_1) \gg Q_i(\calA)\), as \cref{eg:L1-A-eg} illustrates.

\begin{example}\label{eg:L1-A-eg}
    Consider the unit-cost \(2\)-of-\(2\) instance with probabilities \(\vec p=(\varepsilon,\tfrac12)\) for \(\varepsilon\to 0\), and lists \(L_1=(2,1)\) and \(L_0=(1,2)\).
    The two-list policy \(\calA\) probes test \(1\) first and stops if \(X_1=0\), so \(Q_1(\calA) = 1\) and \(Q_2(\calA) = \varepsilon\).
    The 1-verification policy \(L_1\) always probes both tests, so \(Q_1(L_1) = Q_2(L_1) = 1\).
    Hence \(Q_2(L_1)/Q_2(\calA) = 1/\varepsilon\), which is unbounded as \(\varepsilon\to 0\).
\end{example}

This motivates the need for a different approach to connect the performance of the individual lists \(L_1\) and \(L_0\) to the algorithm's policy \(\calA\).

\subsection{Outcome-Dependent Costs}\label{subsec:o-cost}
In order to reconcile the two lists \(L_1\) and \(L_0\), we introduce the \kofn\ problem with ``outcome-dependent'' costs.
Here, the test costs depend on the final outcome (\(\psi=1\) or \(\psi=0\)).
We first show that this problem can still be solved optimally offline (when probabilities are known).

Let \(\vec{c}^1,\vec{c}^0\in\mathbb{R}_{\ge 0}^n\) be two cost vectors, and let \(C^1\) and \(C^0\) denote the cost under \(\vec{c}^1\) and \(\vec{c}^0\), respectively.
For any feasible policy \(\pi\), define its \emph{outcome-dependent cost} by
\begin{equation}\label{eq:outcome-dependent-cost}
    \widetilde{C}(\pi,\vec{x})
    \coloneq
    C^1(\pi,\vec{x}) \cdot \mathds{1}_{\psi(\vec{x})=1}
    +
    C^0(\pi,\vec{x})\cdot \mathds{1}_{\psi(\vec{x})=0}.
\end{equation}
Thus, when the final outcome of the system is \(\psi(\vec x) = b\), every test \(i\) probed is charged \(c_i^b\).
The \emph{outcome-dependent} \kofn\ problem involves finding a feasible policy \(\pi\) with minimum \(\E_{\vec{p}}[\widetilde{C}(\pi ,\vec{X})]\).

\begin{lemma}\label{lem:outcome-dependent-decomposition}
    For any two-list policy \(\calA\) constructed from permutations \(L_0,L_1\),
    \begin{align}\label{eq:outcome-dependent-decomposition}
        \E_{\vec{p}}[\widetilde{C}(\calA,\vec{X})]
        &=
        \Pr_{\vec{p}}[\psi(\vec{X})=1] \cdot
        \E_{\vec{p}}[C^1(L_1,\vec{X})\mid\psi(\vec{X})=1]
        \notag\\
        &\quad+
        \Pr_{\vec{p}}[\psi(\vec{X})=0] \cdot
        \E_{\vec{p}}[C^0(L_0,\vec{X})\mid\psi(\vec{X})=0].
    \end{align}
\end{lemma}

\begin{proof}
    Fix \(b\in\{0,1\}\) and a realization \(\vec{x}\) with \(\psi(\vec{x})=b\).
    We have
    \[
        \widetilde{C}(\calA,\vec{x})
        =
        \sum_{b\in\{0,1\}}
        \mathds{1}_{\psi(\vec{x})=b} \cdot C^b(\calA,\vec{x}) = \sum_{b\in\{0,1\}}
        \mathds{1}_{\psi(\vec{x})=b}\cdot C^b(L_b,\vec{x}).
    \]
    The last equality comes from the fact that \(\calA\) and \(L_b\) probe the same tests under realization \(\vec{x}\) (\cref{lem:realized-decomposition}).
    Taking expectations proves the claim.
\end{proof}

We now choose each permutation to minimize its corresponding term in \labelcref{eq:outcome-dependent-decomposition}.

\begin{theorem}\label{thm:optimal-two-list}
    Let \(\vec{p}\in[0,1]^n\) and \(\vec{c}^1,\vec{c}^0\in\mathbb{R}_{\ge 0}^n\).
    Let \(L_1\) and \(L_0\) order tests by nondecreasing \(c_i^1/p_i\) and \(c_i^0/(1-p_i)\), respectively.
    Then the two-list policy \(\calA\) constructed from \(L_0,L_1\) minimizes the expected outcome-dependent cost over all feasible adaptive policies:
    \[
        \E_{\vec{p}}[\widetilde{C}(\calA,\vec{X})]
        =
        \min_{\pi}
        \E_{\vec{p}}[\widetilde{C}(\pi,\vec{X})].
    \]
\end{theorem}

\begin{proof}
    Fix any feasible adaptive policy \(\pi\).
    For each \(b\in\{0,1\}\), \cref{lem:realized-decomposition,lem:greedy-optimal}, applied with cost vector \(\vec{c}^b\), imply
    \begin{align*}
        \E_{\vec{p}}
        [C^b(\calA,\vec{X})\mid\psi(\vec{X})=b]
        &=
        \E_{\vec{p}}
        [C^b(L_b,\vec{X})\mid\psi(\vec{X})=b] \leq
        \E_{\vec{p}}
        [C^b(\pi,\vec{X})\mid\psi(\vec{X})=b].
    \end{align*}
    Multiplying by \(\Pr_{\vec{p}}[\psi(\vec{X})=b]\) and summing over \(b\in\{0,1\}\) gives
    \[
        \E_{\vec{p}}[\widetilde{C}(\calA,\vec{X})] \le \sum_{b\in\{0,1\}}
        \Pr_{\vec{p}}[\psi(\vec{X})=b] \cdot
        \E_{\vec{p}}
        [C^b(\pi,\vec{X})\mid\psi(\vec{X})=b]
        =
        \E_{\vec{p}}[\widetilde{C}(\pi,\vec{X})].
    \]

    Since \(\pi\) was arbitrary and \(\calA\) is itself feasible, the result follows.
\end{proof}

In particular, setting \(\vec{c}^1=\vec{c}^0=\vec{c}\) recovers an optimal adaptive policy for the classical \kofn\ testing problem \citep[Theorem~4.1]{ben-dovOptimalTestingProcedures1981}.
Our online algorithm however uses this result with \emph{non-uniform} \(\vec{c}^1\) and \(\vec{c}^0\) costs.

\paragraph{Outcome-Dependent Costs Corresponding to Lists \(L_1\) and \(L_0\).}
Suppose that probabilities \(\vec p\) are unknown, but it is known that \(\vec\ell \le \vec p \le \vec u\) for some bounds \(\vec\ell,\vec u\in[0,1]^n\).
In other words, \(\vec\ell\) is an ``optimistic'' lower bound for the true (unknown) probabilities and \(\vec u\) is an ``optimistic'' upper bound.
Note that our online algorithm ensures this w.h.p.
Define \(L_1\) to be the greedy permutation that sorts by nondecreasing \(\frac{c_i}{u_i}\); this is designed to identify \(\psi=1\) quickly.
Similarly, define \(L_0\) to be the greedy permutation that sorts by nondecreasing \(\frac{c_i}{1-\ell_i}\); this is designed to identify \(\psi=0\) quickly.
We call the two-list policy \(\calA\) constructed from these permutations the \emph{optimistic two-list policy}.
Note that this is the online policy in each round.

\begin{definition}\label{def:scaled-costs}
    For a true probability vector \(\vec p\), and bounds \(\vec\ell,\vec u\) such that \(\vec\ell\le\vec p\le\vec u\), define \(\vec{c}^1\) and \(\vec{c}^0\) by
    \[
        c_i^1 \coloneq c_i\cdot\frac{p_i}{u_i}
        \quad\text{and}\quad
        c_i^0 \coloneq c_i\cdot\frac{1-p_i}{1-\ell_i}.
    \]
\end{definition}
Crucially, these costs are used only in our analysis: the algorithm cannot compute these costs as \(p_i\) is unknown.
Observe that we have set \(\vec{c}^1\) such that \(c_i^1/p_i = c_i/u_i\) and \(\vec{c}^0\) such that \(c_i^0/(1-p_i) = c_i/(1-\ell_i)\).
Hence, \(L_1\) and \(L_0\) order tests by nondecreasing \(c_i^1/p_i\) and \(c_i^0/(1-p_i)\), respectively.
By \cref{thm:optimal-two-list}, applied with the true probabilities \(\vec p\) and the cost vectors \(\vec{c}^1,\vec{c}^0\), the optimistic two-list policy \(\calA\) minimizes the expected outcome-dependent cost.
That is, for any adaptive policy \(\pi\), we have
\begin{equation}\label{eq:optimism-scaled}
    \E_{\vec{p}}[\widetilde{C}(\calA,\vec{X})]
    \le
    \E_{\vec{p}}[\widetilde{C}(\pi,\vec{X})].
\end{equation}

Moreover, since \(\vec \ell \le \vec p \le \vec u\), we have \(\vec{c}^0, \vec{c}^1 \le \vec c\); so \(\widetilde{C}(\pi,\vec{x})\le C(\pi,\vec{x})\) for every policy \(\pi\) and realization \(\vec x\).
Hence,
\begin{equation}\label{eq:optimism-true}
    \E_{\vec{p}}[\widetilde{C}(\pi,\vec{X})]
    \le
    \E_{\vec{p}}[C(\pi,\vec{X})].
\end{equation}
Combining inequalities \labelcref{eq:optimism-scaled} and \labelcref{eq:optimism-true} with the optimal policy \(\pi=\pi^*\), we obtain:

\begin{lemma}\label{lem:optimism}
    Fix any \kofn\ instance \((n,k,\vec p,\vec c)\) and any bounds \(\vec\ell,\vec u\in[0,1]^n\) such that \(\vec\ell \le \vec p \le \vec u\).
    Let \(\calA\) be the optimistic two-list policy and \(\pi^*\) be an optimal policy for the instance.
    Then
    \[
        \E_{\vec{p}}[\widetilde{C}(\calA,\vec{X})]
        \le
        \E_{\vec{p}}[\widetilde{C}(\pi^*,\vec{X})]
        \le
        \E_{\vec{p}}[C(\pi^*,\vec{X})]
        = \OPT.
    \]
\end{lemma}

\subsection{Performance of the Optimistic Two-List Policy}\label{subsec:dec-tree}
In this subsection, we view the optimistic two-list policy \(\calA\) as a solution to the original \kofn\ instance under probabilities \(\vec{p}\).
The main result is the following optimality gap (or regret bound).
At a high level, our proof idea is similar to that of the ``stability lemma'' in \citet{ghugeSemibanditLearningMonotone2026}.
The difference is that our result needs to handle a perturbation in the cost structure instead of the probabilities.
Moreover, our result relies on some properties specific to \kofn.

\paragraph{Decision-Tree View.}
We will view \(\calA\) as a decision tree.
Each node \(v\) corresponds to probing a test and the branches out of node \(v\) correspond to the test outcome.
We extend the cost notation from tests to nodes in the natural way.
For a node \(v\) that probes test \(i\), set \(c_v\coloneq c_i\) and \(c_v^b\coloneq c_i^b\) for \(b\in\{0,1\}\).
Let \(Q_v\) denote the probability that \(\calA\) reaches node \(v\).
For any node \(v\) and \(b\in\{0,1\}\), let
\[
    \rho_v^b\coloneq\Pr_{\vec p}\bigl[\psi(\vec X)=b \bigm| \calA\text{ reaches }v\bigr].
\]

\begin{lemma}\label{lem:one-round-regret}
    For the true distribution \(\vec p\) and bounds \(\vec \ell\), \(\vec u\) such that \(\vec \ell \le \vec p \le \vec u\), the optimistic two-list policy \(\calA\) satisfies the following bound:
    \[
        \E_{\vec{p}}[C(\calA,\vec{X})]-\OPT\le\sum_{i=1}^nQ_i(\calA)\,\sqrt{c_iC } \left(\frac{u_i-p_i}{\sqrt{u_i}}+\frac{p_i-\ell_i}{\sqrt{1-\ell_i}}\right),
    \]
    where \(Q_i(\calA)\coloneq\Pr[i\in S(\calA,\vec X)]\) denotes the probability that policy \(\calA\) probes \(i\).
\end{lemma}
\begin{proof}
    Using \cref{lem:optimism}, it suffices to bound \(\E_{\vec{p}}[C(\calA,\vec{X})-\widetilde{C}(\calA,\vec{X})]\).
    By expanding the expectation we have:
    \begin{align}
        \E_{\vec{p}}[C(\calA,\vec{X})-\widetilde{C}(\calA,\vec{X})]
        &=\sum_{v} Q_v \left((c_v-c_v^1)\rho_v^1+(c_v-c_v^0)\rho_v^0\right)\notag \\
        &=\sum_{i=1}^n \sum_{v:\,v\text{ probes }i} Q_v \left((c_i-c_i^1)\rho_v^1+(c_i-c_i^0)\rho_v^0\right)\notag \\
        &=\sum_{i=1}^n c_i \sum_{v:\,v\text{ probes }i} Q_v \left(\frac{u_i-p_i}{u_i}\rho_v^1+\frac{p_i-\ell_i}{1-\ell_i}\rho_v^0\right), \label{eq:node-sum}
    \end{align}
    where the third equality follows from \cref{def:scaled-costs}.

    We show in \Cref{lem:node} below that \(\rho_v^1\le\sqrt{u_iC /c_i}\) and \(\rho_v^0\le\sqrt{(1-\ell_i)C /c_i}\).
    Hence,
    \begin{align*}
        &\E_{\vec{p}}[C(\calA,\vec{X})-\widetilde{C}(\calA,\vec{X})]\\
        &\qquad\le\sum_{i=1}^n \sum_{v:\,v\text{ probes }i} Q_v\left(\frac{c_{i}(u_{i}-p_{i})}{u_{i}}\sqrt{\frac{u_{i}C }{c_{i}}}+\frac{c_{i}(p_{i}-\ell_{i})}{1-\ell_{i}}\sqrt{\frac{(1-\ell_{i})C }{c_{i}}}\right)\\
        &\qquad=\sum_{i=1}^n \,\sqrt{c_{i}C }\left(\frac{u_{i}-p_{i}}{\sqrt{u_{i}}}+\frac{p_{i}-\ell_{i}}{\sqrt{1-\ell_{i}}}\right) \sum_{v:\,v\text{ probes }i} Q_v\\
        &\qquad=\sum_{i=1}^nQ_i(\calA)\,\sqrt{c_iC }\left(\frac{u_i-p_i}{\sqrt{u_i}}+\frac{p_i-\ell_i}{\sqrt{1-\ell_i}}\right).
    \end{align*}
    The second equality uses the fact that the events ``\(\calA\) reaches \(v\)'' for nodes \(v\) that probe \(i\), are mutually disjoint.
    This completes the proof.
\end{proof}

\begin{figure}[ht]
    \centering
    \begin{tikzpicture}[x=0.8cm,y=0.8cm,font=\small]
        \newcommand{\probed}[3]{\draw (#1,0) rectangle (#2,1); \node at ({(#1+#2)/2},0.5) {#3};}
        \newcommand{\before}[3]{\fill[blue!12] (#1,0) rectangle (#2,1);
            \fill[pattern=dots,pattern color=blue!60!black] (#1,0) rectangle (#2,1);
        \draw (#1,0) rectangle (#2,1); \node[fill=white,inner sep=1pt] at ({(#1+#2)/2},0.5) {#3};}
        \newcommand{\inV}[3]{\fill[orange!30] (#1,0) rectangle (#2,1);
            \fill[pattern=north east lines,pattern color=orange!60!black] (#1,0) rectangle (#2,1);
        \draw (#1,0) rectangle (#2,1); \node[fill=white,inner sep=1pt] at ({(#1+#2)/2},0.5) {#3};}
        \before{0}{1}{?}
        \probed{1}{2}{\(0\)}
        \probed{2}{3}{\(1\)}
        \before{3}{4}{?}
        \probed{4}{5}{\(0\)}
        \inV{5}{6}{?}
        \probed{6}{7}{\(1\)}
        \probed{7}{8}{\(0\)}
        \inV{8}{9}{?}
        \inV{9}{10}{?}
        \inV{10}{11}{?}
        \inV{11}{12}{?}
        \draw[very thick] (5,0) rectangle (6,1);
        \node[left] at (0,0.5) {\(L_1\)};
        \draw[dashed,very thick] (8,-0.25) -- (8,1.35);
        \node[above] at (8,1.35) {\(j_1\)};
        \draw[-latex,thick] (5.5,-0.8) node[below] {\(i\)} -- (5.5,-0.05);
    \end{tikzpicture}
    \par\smallskip {\small \(0,1\) : probed tests \quad \(?\) : unprobed tests (\(U\)) \quad \swUV\ \(P\) \quad \swV\ \(V\) \par}
    \caption{Example of policy \(\calA\) at node \(v\).
        Here \(n=12\), \(k=5\) and we focus on list \(L_1\).
        So far, \(a=2\) ones and \(3\) zeros have been observed.
        The pointer \(j_1=k+3=8\) and \(L_1[j_1]\) contains \(k-a=3\) unprobed tests.
        The test \(i\) probed at this node lies in \(L_1[j_1]\cap U\).
        Set \(P\subseteq U\) denotes all unprobed tests that precede \(i\), and \(V\subseteq U\) consists of all unprobed tests at \(i\) or later.
        We have \(|P|\le k-a-1=2\).
    If \(\psi(\vec X)=1\) then some 1-outcome must occur in \(V\).}
    \label{fig:pointer}
\end{figure}
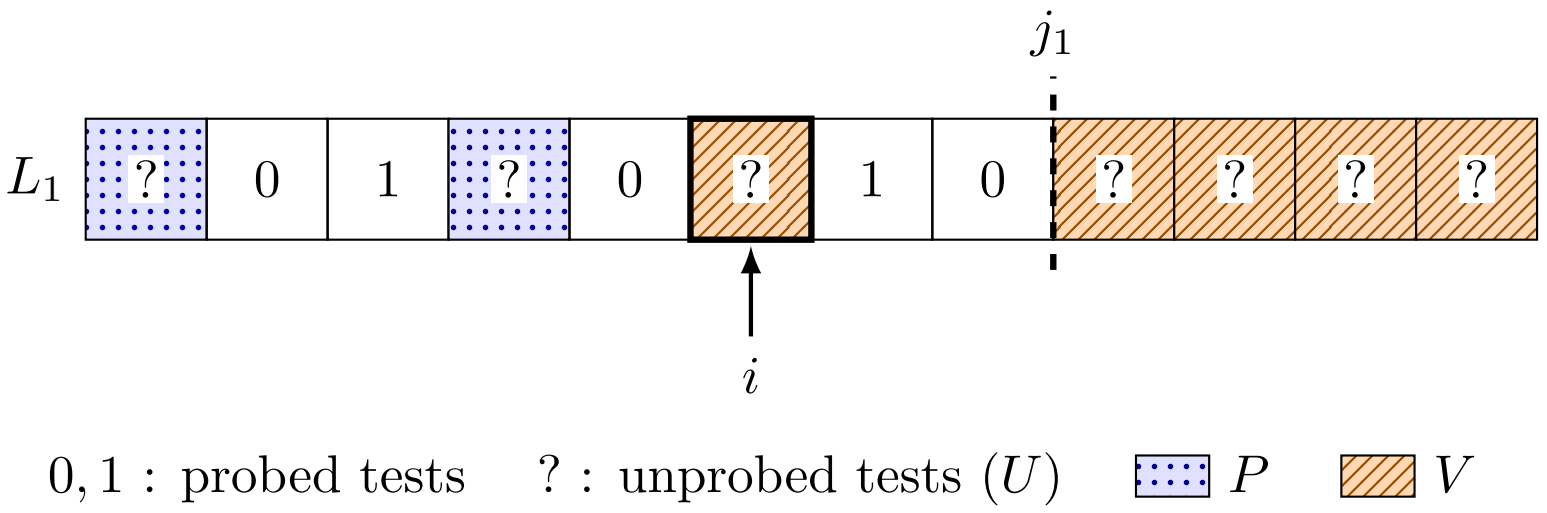

\begin{lemma}\label{lem:node}
    Suppose that policy \(\calA\) reaches node \(v\) that probes \(i\).
    Then we have
    \[
        \rho_v^1\le\min\left\{1,\sqrt\frac{u_{i}\,C }{c_{i}}\right\} \qquad\mbox{and}\qquad
        \rho_v^0 \le\min\left\{1,\sqrt\frac{(1-\ell_{i})\,C }{c_{i}}\right\}.
    \]
\end{lemma}
\begin{proof}
    We prove only the first inequality, which involves \(\rho_v^1 = \Pr_{\vec p}\bigl[\psi(\vec X)=1 \bigm| \calA\text{ reaches }v\bigr]\); the second inequality can be proved in a symmetric manner.
    At node \(v\), let \(U\) denote the set of unprobed tests (so tests \([n]\setminus U\) have been performed before reaching node \(v\)), and let \(a\) be the number of ones observed before node \(v\).
    We know that \(a \le k-1\): otherwise, the policy would have terminated by node \(v\) and there would be no further probes.
    Moreover, if \(\psi(\vec X) = 1\), the policy still needs to observe \(k - a\) ones among the unprobed tests \(U\).

    Recall from the definition of the two-list policy \(\calA\) (Algorithm~\ref{alg:two-list}) that \(j_1\) is the pointer in the \(L_1\) list, which is initialized to \(k\) and incremented whenever a probed test has outcome \(0\).
    This update rule implies that the prefix \(L_1[j_1]\) always contains exactly \(k\) tests that are either unprobed or observed to have outcome \(1\).
    When the policy reaches node \(v\), we have observed exactly \(a\) ones: so the number of unprobed tests in \(L_1[j_1]\) is \(|L_1[j_1]\cap U|=k-a\).
    Let
    \[
        P=\{\ell \in U : \ell \mbox{ appears before \(i\) in list }L_1\},
    \]
    where \(i\in U\) is the test probed at node \(v\).
    Note that test \(i\) lies in \(L_1[j_1]\) by Algorithm~\ref{alg:two-list}.
    So, \(P\subseteq L_1[j_1] \setminus \{i\}\) and \(|P|\le |L_1[j_1]\cap U|-1=k-a-1\).
    See Figure~\ref{fig:pointer} for an example.

    We now claim that conditioned on \(\calA\) reaching \(v\), if \(\psi(\vec X) = 1\) then there must be some test with outcome \(1\) among \(V \coloneq \{i\}\cup\{j\in U : j \text{ appears after } i \text{ in } L_1\} = U\setminus P\).
    Suppose not: then all tests in \(V\) have a 0-outcome, which means the maximum number of ones that can be observed is \(a+|P|\le k-1\) (\(a\) ones are observed before \(v\) and at most \(|P|\) can be observed at \(v\) or later).
    This would contradict \(\psi(\vec X) = 1\).
    Thus, we have:
    \begin{align*}
        \rho_v^1
        &\,\le\, \Pr[\exists j\in V:X_j=1\mid\calA\text{ reaches }v] \, = \, \Pr[\exists j\in V:X_j=1] \, \le \, \min\Big\{1,\sum_{j\in V}p_j\Big\}.
    \end{align*}
    Above, the equality follows from the fact that event ``\(\calA\) reaches \(v\)'' is independent of the outcomes of tests \(U\) (which are unprobed before \(v\)), and that \(V\subseteq U\).
    The second inequality is by the union bound.
    Using the fact that \(L_1\) is sorted by nondecreasing order of \(\frac{c_j}{u_j}\) and that \(i\) appears (in list \(L_1\)) before any other test of \(V\), we have \(\frac{c_i}{u_i} \le \frac{c_j}{u_j}\) for all \(j \in V\).
    Thus,
    \[
        \sum_{j\in V}p_j \, \le\, \sum_{j\in V}u_j \, \le\, \frac{u_i}{c_i}\sum_{j\in V}c_j \,\le\, \frac{u_iC }{c_i}.
    \]
    The first inequality uses \(\vec{p}\le \vec{u}\) and the second inequality is by \(u_j\le \frac{u_i}{c_i} \cdot c_j\) for all \(j\in V\).
    We now have:
    \[
        \rho_v^1 \,\le\, \min\Big\{1,\frac{u_iC }{c_i}\Big\}\, \le\, \sqrt{\frac{u_iC }{c_i}},
    \]
    where the last inequality uses the fact that \(\min\{1,x\}\le\sqrt{x}\) for \(x\ge0\).
\end{proof}

\subsection{The Online Algorithm}\label{subsec:regret}
We now present the online algorithm for \kofn\ testing formally.
The main idea is to maintain empirical estimates \(\hat p_i\) of each test probability \(p_i\), and shift them to obtain ``optimistic'' lower bounds \(\ell_i\) and upper bounds \(u_i\).
We use the empirical Bernstein's inequality to choose the ``confidence width'' \(u_i-\ell_i\) and ensure that \(\vec{\ell}\le \vec{p} \le \vec{u}\) with high probability (this is referred to as the good event).
Then, we use the optimistic two-list policy where \(L_1\) (resp.\@ \(L_0\)) orders tests by \(\frac{c_i}{u_i}\) (resp.\@ \(\frac{c_i}{1-\ell_i}\)).
Algorithm~\ref{alg:optimistic-two-list} describes this formally.

\begin{algorithm}[h]
    \caption{Semi-Bandit Learning Algorithm}
    \label{alg:optimistic-two-list}
    \begin{algorithmic}[1]
        \For{\(t=1,\dots,T\)} \Comment{rounds are indexed \(t\)}
        \ForAll{test \(i\in[n]\)}
        \State Compute the empirical mean \(\hat p_i\) using the \(N_i^t\) samples of \(X_i\) observed so far.
        \State Set half-width \(\varepsilon_i \gets \sqrt{2\eta_i \,\hat p_i (1-\hat p_i )}+\frac73\eta_i\) where \(\eta_i =\frac{2\log(2nT)}{N_i^t-1}\). \Comment{if \(N^t_i\le 1\) set \(\varepsilon_i \gets 1\)}
        \State Set \(\ell_i \gets \max\{0,\hat p_i -\varepsilon_i \}\) and \(u_i \gets \min\{1,\hat p_i +\varepsilon_i \}\).
        \EndFor
        \State Construct lists \(L_1\) and \(L_0\) by increasing order of \(\frac{c_i}{u_i}\) and \(\frac{c_i}{1-\ell_i}\) respectively.
        \State Run two-list policy \(\calA\) using \(L_1,L_0\) on realization \(\vec x^t\).
        \State For each probed test \(i\in S(\calA ,\vec x^t)\), set \(N^{t+1}_i\gets N^t_i+1\) and record its outcome \(x_i^t\). \EndFor
    \end{algorithmic}
\end{algorithm}

We first state a useful concentration inequality, the empirical Bernstein inequality; this follows from \citet[Theorem~4]{maurerEmpiricalBernsteinBounds2009}.
\begin{lemma}[Empirical Bernstein inequality]
    \label{lem:emp-bernstein}
    Let \(X\sim\bern(p)\) and let \(\hat p\) be the empirical estimate of \(p\) obtained from \(m\ge 2\) i.i.d. samples of \(X\).
    For any \(\delta>0\), with probability at least \(1-\delta\):
    \[
        \abs{p-\hat p}\le\sqrt{2\eta\,\hat p(1-\hat p)}+\frac73\eta, \qquad \mbox{where } \eta = \frac{\log(4/\delta)}{m-1}.
    \]
\end{lemma}

The next lemma uses this concentration inequality and a union bound across all tests \(i\) and rounds \(t\).
This will be used to ensure \(\vec{\ell}\le \vec{p} \le \vec{u}\) in every round, with high probability.
\begin{lemma}\label{lem:good-event}
    With probability at least \(1-\frac{1}{nT}\), for each \(i \in[n]\) and \(t\in [T]\) with \(N_i^t\ge2\), the empirical probability \(\hat p_i^t\) of test \(i\) in round \(t\) satisfies:
    \begin{equation}\label{eq:good-it}
        \abs{p_i-\hat p_i^t} \le\sqrt{2\eta_i^t\,\hat p_i^t(1-\hat p_i^t)}+\frac73\eta_i^t, \quad \mbox{where } \eta_i^t=\frac{2\log(2nT)}{N_i^t-1}.
    \end{equation}
    Hence, in each round \(t\), we have \(\ell_i\le p_i\le u_i\) for each \(i\in [n]\).
\end{lemma}
\begin{proof}
    For \(i\in[n]\) and \(m\in\{2,\dots,T\}\), let \(B_{i,m}\) denote the ``bad'' event that the condition in \eqref{eq:good-it} fails for \(i\) at some round \(t\) with \(N_i^t=m\).
    By \cref{lem:emp-bernstein} with \(\delta=1/(nT)^2\), we have \(\Pr[B_{i,m}]\le\frac{1}{(nT)^2}.\)
    Thus, by a union bound,
    \[
        \Pr\left[\bigcup_{i=1}^{n}\bigcup_{m=2}^{T}B_{i,m}\right]
        \,\, \le \,\, \sum_{i=1}^{n}\sum_{m=2}^{T}\Pr[B_{i,m}]
        \,\, \le \,\, \frac{1}{nT},
    \]
    which completes the proof of \eqref{eq:good-it}.

    By definition of the width \(\varepsilon_i\) and the lower/upper probabilities \(\ell_i\) and \(u_i\) (see Algorithm~\ref{alg:optimistic-two-list}), it follows that in each round \(t\) we have \(\ell_i\le p_i\le u_i\) for all \(i\in [n]\).
\end{proof}

Below, we use \(\calG\) to denote the \textit{``good'' event} corresponding to the condition \eqref{eq:good-it} holding for all tests \(i\) and rounds \(t\).
The main part of the analysis assumes that \(\calG\) holds; note that the complement \(\neg \calG\) occurs with tiny probability.

\paragraph{Regret Bound Assuming the Good Event.}
We are now ready to bound the regret of our online algorithm.
For each round \(t\), let \(\H^{t-1}\) denote the \emph{history} before round \(t\); this consists of all samples observed in rounds \(1,\dots ,t-1\).
Note that the policy \(\calA^t\) used in round \(t\) (see Algorithm~\ref{alg:optimistic-two-list}) is fully determined by the history \(\H^{t-1}\).
Conditioned on \(\H^{t-1}\), the expected regret in round \(t\) is
\[
    R_t\coloneq\E_{\vec{X^t}}[C(\calA^t,\vec X^t)\mid\mathcal{H}^{t-1}]-\OPT.
\]
So, the total regret of our algorithm is:
\[
    R(T) = \sum_{t=1}^T \E_{\H^{t-1}}[R_t] .
\]

\paragraph{Single Round Regret.}
Consider any round \(t\) and fix its history \(\H^{t-1}\).
Note that this also fixes the values of \(\vec\ell^t\), \(\vec u^t\) and \(N_i^t\) for all \(i\in[n]\).
As we conditioned on the good event \(\calG\), by Lemma~\ref{lem:good-event}, we have \(\ell_i\le p_i\le u_i\) for all \(i\).
So, we can apply \cref{lem:one-round-regret} to obtain:
\begin{equation}\label{eq:Rt-1round}
    R_t = \E_{\vec{X^t}}[C(\calA^t,\vec X^t)]-\OPT \le \sum_{i=1}^nQ_i(\calA^t)\,\sqrt{c_iC } \left(\frac{u_i-p_i}{\sqrt{u_i}}+\frac{p_i-\ell_i}{\sqrt{1-\ell_i}}\right).
\end{equation}
The next (technical) lemma is used to bound the individual error terms \(\frac{u_i-p_i}{\sqrt u_i}\) and \(\frac{p_i-\ell_i}{\sqrt{1-\ell_i}}\).
\begin{lemma}\label{lem:width}
    Let \(p,\hat p\in[0,1]\) and \(\eta>0\), and let \(\varepsilon\coloneq\sqrt{2\eta\,\hat p(1-\hat p)}+\frac73\eta\), \(\ell\coloneq\max\{0,\hat p-\varepsilon\}\) and \(u\coloneq\min\{1,\hat p+\varepsilon\}\).
    If \(\abs{p-\hat p}\le\varepsilon\), then
    \[
        \frac{u-p}{\sqrt u}\le 6\sqrt\eta,
        \qquad
        \frac{p-\ell}{\sqrt{1-\ell}}\le 6\sqrt\eta.
    \]
\end{lemma}
\begin{proof}
    Using \(\abs{p - \hat p} \le\varepsilon\) and the definitions of \(\ell\) and \(u\), we have \(\ell \le p \le u\).

    We now upper bound \(\frac{u-p}{\sqrt u}\).
    Let \(\bar u \coloneq \hat p + \varepsilon\); so \(u=\min(\bar u , 1)\).
    Using the fact that \(x \to \frac{x-p}{\sqrt{x}}\) is increasing and \(u\le \bar u\), we have
    \begin{align*}
        \frac{u-p}{\sqrt{u}}
        &\le \frac{\bar u - p}{\sqrt{\bar u}} \,=\, \frac{\hat p - p +\varepsilon}{\sqrt{\bar u}} \,\le\, \frac{2\varepsilon}{\sqrt{\bar u}} \, =\, \frac{2\sqrt{2\eta\,\hat p(1-\hat p)}}{\sqrt{\bar u}} + \frac{14\eta}{3\sqrt{\bar u}} \,\le\, 2\sqrt{2\eta} + \frac{14\eta}{3\sqrt{7\eta/3}} \,\le\, 6\sqrt{\eta}.
    \end{align*}
    Above, the second inequality uses \(\abs{p - \hat p} \le \varepsilon\), the second equality uses the definition of \(\varepsilon\), and the third inequality is by \(\bar u \ge \max(\hat p , \varepsilon)\ge \max(\hat p , \frac{7\eta}{3})\).

    For the second term \(\frac{p-\ell}{\sqrt{1-\ell}} = \frac{1-\ell - (1-p)}{\sqrt{1-\ell}}\), we use \(\bar \ell = \hat p -\varepsilon\); so \(1-\ell =\min(1-\bar\ell , 1)\) and \(1-\bar \ell \ge \max(1-\hat p , \varepsilon)\ge \max(1-\hat p , \frac{7\eta}{3})\).
    The rest of the proof is identical to the previous case:
    \begin{align*}
        \frac{1-\ell -(1-p)}{\sqrt{1-\ell}}
        &\le \frac{1-\bar\ell -(1-p)}{\sqrt{1-\bar\ell}} \,\le\, \frac{2\varepsilon}{\sqrt{1-\bar\ell}} \, =\, \frac{2\sqrt{2\eta\,\hat p(1-\hat p)}}{\sqrt{1-\bar\ell}} + \frac{14\eta}{3\sqrt{1-\bar\ell}} \,\le\, 6\sqrt{\eta}.
    \end{align*}
    This completes the proof.
\end{proof}
Using Lemma~\ref{lem:width} and \eqref{eq:Rt-1round}, we get
\begin{equation*}
    R_t \le 12\cdot \sum_{i=1}^nQ_i(\calA^t)\,\sqrt{c_iC }\cdot \sqrt{\eta_i} .
\end{equation*}
Recall that \(\eta_i =\frac{2\log(2nT)}{N_i^t-1}\), where \(N^t_i\) is the number of observed samples of \(i\) before round \(t\).
When \(N^t_i\le 1\), the \(\sqrt{\eta_i}\) upper bound term is meaningless: in this case we just use the trivial upper bound of \(c_i\) on the regret contribution from any probed test \(i\).
So, we obtain:
\begin{equation}\label{eq:Rt}
    R_t \le 12 \sum_{i : N^t_i\ge 2} Q_i(\calA^t)\,\sqrt{c_iC }\cdot \sqrt{\frac{2\log(2nT)}{N_i^t-1}} \,+\, \sum_{i : N^t_i\le 1} Q_i(\calA^t)\cdot c_i \,\,\le\,\, 12 \sum_{i =1}^n Q_i(\calA^t)\,\sqrt{c_iC }\cdot g(N^t_i),
\end{equation}
where function \(g\) is defined as \(g(m) = \sqrt{\frac{2\log(2nT)}{m -1}}\) if \(m\ge 2\) and \(g(m)=1\) otherwise.
We have the following property of function \(g\):
\begin{equation}\label{eq:g-def}
    \sum_{m=0}^T g(m) = 2+ \sqrt{2\log(2nT)} \sum_{w=1}^{T-1} \frac{1}{\sqrt{w}} \le 3+2 \sqrt{2T\cdot \log(2nT)}.
\end{equation}

\paragraph{Summing over Rounds.}
Thus, the total regret conditioned on the good event can be bounded as follows (we drop the explicit conditioning on \(\calG\) in the expectations to keep notation simple).
\allowdisplaybreaks
\begin{align*}
    \E[R(T)|\calG] &\le 12 \sum_{t=1}^T\E_{\H^{t-1}}\left[\sum_{i=1}^nQ_i(\calA^t) \sqrt{c_iC } \cdot g(N_i^t)\right]\\
    & =\, 12\sum_{t=1}^T \E_{\H^{t-1}}\left[\sum_{i=1}^n \E_{\vec{X^t}} \left[ \mathds{1}_{i\in S(\calA^t,\vec X^t)}\right]\cdot \sqrt{c_iC } \cdot g (N_i^t)\right]\\
    &=\, 12 \cdot \E \left[ \sum_{t=1}^T\sum_{i=1}^n \mathds{1}_{i\in S(\calA^t,\vec X^t)}\cdot \sqrt{c_iC }\cdot g(N_i^t)\right]\,\,=\,\, 12 \cdot \E \left[ \sum_{i=1}^n \sum_{t=1}^T \mathds{1}_{i\in S(\calA^t,\vec X^t)}\cdot \sqrt{c_iC }\cdot g(N_i^t)\right]\\
    &\le 12 \sum_{i=1}^n \sqrt{c_iC }\cdot \sum_{m=0}^T g(m) \,\,\le \,\, O(\sqrt{T\cdot \log(nT)}) \sum_{i=1}^n \sqrt{c_iC }
    \,\,\le \, O(\sqrt{n T\cdot \log(nT)}) \cdot C .
\end{align*}
Above, the first inequality uses \eqref{eq:Rt}, the first equality is by the definition of \(Q_i(\calA^t)\) being the probability of probing \(i\) in policy \(\calA^t\).
The second inequality uses the fact that the counter \(N_i^t\) increments by one iff test \(i\) is probed in round \(t-1\).
The third inequality uses \eqref{eq:g-def}, and the last inequality is by Cauchy--Schwarz inequality.

\paragraph{Handling the Bad Event.}
We now prove a bound on the (unconditional) expected regret, which accounts for the bad event \(\neg\calG\).
This just uses the trivial upper bound of \(R(T)\le C\cdot T\) under the bad event and \(\Pr[\neg \calG]\le \frac1{nT}\) (by Lemma~\ref{lem:good-event}).
Formally, \(\E[R(T)]\) is at most:
\[
    \E[R(T)|\calG] + \Pr[\neg \calG]\cdot \E[R(T)|\neg \calG] \le \E[R(T)|\calG] + \Pr[\neg \calG]\cdot C\cdot T\le \E[R(T)|\calG] + C ,
\]
which is \(O(\sqrt{n T\cdot \log(nT)}) \cdot C\) by the analysis above.
This completes the proof of Theorem~\ref{thm:adap}.

\section{Lower Bound}\label{sec:lower-bound}
We now prove Theorem~\ref{thm:lb}, which shows that our regret upper bound is tight up to a logarithmic factor.
The lower bound holds even for \(1\)-of-\(n\) testing.
We will show that for every \(n\), \(T\) and \(C\), there are \(1\)-of-\(n\) instances with total cost \(C\) on which every learning algorithm has regret \(\Omega\bigl(C\cdot\min\{\sqrt{nT},T\}\bigr)\).
In these instances, each test costs \(\frac Cn\) and passes with probability about \(\frac{1}{4n}\).
Probing stops at the first passed test, so a round probes \(\Theta(n)\) tests.
An unknown subset of the tests is ``high'': these pass with the slightly larger probability \(\frac{1+\varepsilon}{4n}\).
The optimal policy probes the high tests first, and every pair of tests that is probed in the wrong order increases the expected cost by about \(\frac{\varepsilon C}{8n^2}\).
A policy that does not know which tests are high orders \(\Theta(n^2)\) pairs wrongly, and so it loses \(\Theta(\varepsilon C)\) per round.
On the other hand, each test is observed at most once per round, and one observation carries only \(O(\varepsilon^2/n)\) information about whether the test is high.
So the learner needs \(\Omega(n/\varepsilon^2)\) rounds before it can order the tests correctly.
This gives regret of order \(\min\{\varepsilon CT,\,nC/\varepsilon\}\), and choosing \(\varepsilon\approx\sqrt{n/T}\) gives the bound.

\paragraph{The Hard Instances.}
Let \(\varepsilon\coloneq\frac12\min\bigl\{\sqrt{n/T},\,2\bigr\}\le 1\) and \(\delta\coloneq\frac{\varepsilon}{4n}\).
Each instance is indexed by a binary string \(\theta \in \{0, 1\}^n\).
For each \(\theta\) we define the probability vector of instance \(\theta\) by setting
\[
    p_i\;\coloneq\;\frac{1}{4n}+\delta\,\theta_i
    \qquad\text{for all }i\in[n].
\]
We call test \(i\) \emph{high} if \(\theta_i = 1\) and \emph{low} otherwise.
Moreover, we set all costs to be uniform with \(c_i = \frac{C}n\) for all tests \(i \in [n]\).
The reason we keep both parameters \(C\) and \(n\) (instead of setting \(C=n\)) is to track the regret dependence on each parameter.
Let \(\E_\theta\) and \(\OPT_\theta\) denote the expectation and optimal cost under instance \(\theta\).

For the \(1\)-of-\(n\) problem, any policy corresponds to a permutation \(\sigma\) of the tests, where a test is performed only if all previous tests failed.
The expected cost of any such policy \(\sigma\) is:
\begin{equation}\label{eq:lb-cost}
    \E_\theta[C(\sigma,\vec X)]
    \;=\;\frac Cn\sum_{\ell=1}^{n}\;\prod_{j<\ell}\bigl(1-p_{\sigma(j)}\bigr).
\end{equation}

It is known that for \(1\)-of-\(n\) systems, sorting by increasing \(c_i/p_i\) is optimal \citep{butterworthReliabilityFaultTestingModels1972}.
For our instance family, this means that an optimal policy probes the high tests before the low tests.
Given an instance \(\theta\) and permutation \(\sigma\), a pair \(j,j'\) of tests is called an \emph{inversion} if \(j\) appears before \(j'\) in \(\sigma\), but \(j\) is low and \(j'\) is high (i.e., \(\theta_j=0\) and \(\theta_{j'}=1\)).
Let \(I_\theta(\sigma)\) be the number of inversions of \(\sigma\) in instance \(\theta\).
We first relate the optimality gap to the number of inversions.
\begin{lemma}\label{lem:lb-gap}
    For any instance \(\theta\) and permutation \(\sigma\), we have
    \[
        \E_\theta[C(\sigma,\vec X)]-\OPT_\theta
        \;\ge\;\frac{C\delta}{2n}\cdot I_\theta(\sigma).
    \]
\end{lemma}
\begin{proof}
    We proceed by induction on \(I_\theta(\sigma)\).
    The base case of \(I_\theta(\sigma)=0\) is trivial.
    We now assume that \(I_\theta(\sigma)\ge 1\).
    As there is at least one inversion, there must be two consecutive tests in \(\sigma\), say \(a=\sigma(\ell)\) and \(b=\sigma(\ell+1)\), where \(a\) is low and \(b\) is high.
    Define permutation \(\sigma'\) obtained from \(\sigma\) by swapping \(a\) and \(b\).
    In \eqref{eq:lb-cost}, only the term \(\ell+1\) changes, so:
    \begin{align}
        \E_\theta[C(\sigma,\vec X)]-\E_\theta[C(\sigma',\vec X)]
        &= \frac Cn\Bigl(\prod_{j<\ell}\bigl(1-p_{\sigma(j)}\bigr)\Bigr)\bigl((1-p_a)-(1-p_b)\bigr) \notag \\
        &= \frac Cn\,(p_b-p_a)\prod_{j<\ell}\bigl(1-p_{\sigma(j)}\bigr)\notag \\
        &\ge \frac Cn\cdot\delta\cdot\frac12 = \frac{C\delta}{2n},\label{eq:LB-swap}
    \end{align}
    where the inequality uses \(p_b-p_a=\delta\) and the fact that
    \[
        \prod_{j<\ell}\bigl(1-p_{\sigma(j)}\bigr)
        \ge 1-\sum_{j<\ell} p_{\sigma(j)}
        \ge 1-n\cdot\frac{1}{2n}
        = \frac12 .
    \]
    Moreover, \(I_\theta(\sigma')= I_\theta(\sigma)-1\).
    By induction on \(\sigma'\), \(\E_\theta[C(\sigma',\vec X)]-\OPT_\theta \;\ge\;\frac{C\delta}{2n}\cdot I_\theta(\sigma')\).
    Combined with \eqref{eq:LB-swap}, this completes the proof.
\end{proof}

\begin{proof}[Proof of Theorem~\ref{thm:lb}]
    Fix \emph{any} online learning algorithm.
    Let \(\sigma^t\) denote the online algorithm's permutation in round \(t\).
    Note that \(\sigma^t\) depends on the observations in rounds \(1, 2,\dots,t-1\).
    Applying \cref{lem:lb-gap} in each round implies that the expected regret under any instance \(\theta\),
    \begin{equation}\label{eq:lb-regret}
        R_\theta
        \ge \frac{C\delta}{2n}\sum_{t=1}^T \E_\theta\bigl[I_\theta(\sigma^t)\bigr].
    \end{equation}

    Let \(\Theta\) denote the uniform distribution of instances \(\theta \in \{0,1\}^n\).
    Using a standard KL divergence argument, we will show that:
    \begin{equation}\label{eq:LB-kl-arg}
        \Pr_{\Theta}\left[ i,j \mbox{ are inverted in }\sigma^t\right]\,\,\ge \,\,\frac{1}{8},\quad \forall i,j \in [n], \, t\in[T].
    \end{equation}
    We first complete the proof using this inequality.
    By \eqref{eq:lb-regret},
    \begin{align*}
        \E_{\Theta} [R_\theta]
        & \ge \frac{C\delta}{2n}\sum_{t=1}^T\,
        \E_{\Theta} \bigl[I_\theta(\sigma^t)\bigr] = \frac{C\delta}{2n}\sum_{t=1}^T\sum_{\{i,j\}}
        \Pr_{\Theta}\bigl[ i,j \text{ inverted in }\sigma^t\bigr] \\
        &\underset{\eqref{eq:LB-kl-arg}}{\ge} \,\, \frac{C\delta}{2n}\cdot T\cdot\frac{n(n-1)}2\cdot\frac18
        = \frac{C\varepsilon T(n-1)}{128n}
        \ge \frac{C}{512}\min\bigl\{\sqrt{nT},\,T\bigr\}.
    \end{align*}
    The last inequality is by definition of \(\varepsilon\).
    As this lower bound holds for any online algorithm, it completes the proof of Theorem~\ref{thm:lb}.

    \noindent\textbf{Proof of \eqref{eq:LB-kl-arg}.}
    Fix any pair of tests \(i,j\in[n]\) and round \(t\in[T]\).
    We condition on the \(\theta\) values of all tests other than \(i\) and \(j\); below we use \(\theta' =\langle \theta_h : h\in [n]\setminus\{i,j\}\rangle\).
    Fix any vector \(v\in \{0,1\}^{n-2}\).
    Let \(P\) denote the distribution of observed outcomes (in the online algorithm) under the instance with \(\theta_i=1, \theta_{j}=0\) and \(\theta'=v\).
    Similarly, let \(Q\) denote the distribution seen under the instance with \(\theta_i=0, \theta_{j}=1\) and \(\theta'=v\).
    For each test \(h\), let \(N_h\le T\) be the number of rounds in which \(h\) is probed.
    The two instances above differ only in tests \(i\) and \(j\), and the outcomes of different tests are independent.
    So we can decompose the KL-divergence as in \citep[Lemma~15.1]{lattimoreBanditAlgorithms2020}, and write \(\mathrm{KL}(P \,\|\,Q)\) as:
    \begin{align*}
        & \E_{P}[N_i]\cdot\mathrm{KL}\Bigl(\bern\bigl(\tfrac1{4n}+\delta\bigr)\,\Big\|\,\bern\bigl(\tfrac1{4n}\bigr)\Bigr) + \E_{P}[N_{j}]\cdot\mathrm{KL}\Bigl(\bern\bigl(\tfrac1{4n}\bigr)\,\Big\|\,\bern\bigl(\tfrac1{4n}+\delta\bigr)\Bigr)\\
        &\qquad\le 2T\cdot\frac{\delta^2}{\frac1{4n}\cdot\frac34}
        = \frac{2T\varepsilon^2}{3n}
        \le \frac16 .
    \end{align*}
    The first inequality uses \(N_i,N_{j}\le T\) and \(\mathrm{KL}(\bern(a)\,\|\,\bern(b))\le\frac{(a-b)^2}{b(1-b)}\), with \(b\ge\frac1{4n}\) and \(1-b\ge\frac34\).
    The equality uses \(\delta=\frac{\varepsilon}{4n}\), and the last inequality uses \(\varepsilon^2\le\frac{n}{4T}\).
    By Pinsker's inequality, the total-variation distance \(TV(P,Q)\le \sqrt{\tfrac12\,\mathrm{KL}(P \,\|\,Q)}\le \frac12\).

    Let \(\calE\) denote the event that \(j\) appears before \(i\) in permutation \(\sigma^t\).
    Clearly,
    \[
        \Pr_P[\calE] + \Pr_Q[\neg \calE] \ge 1 -|\Pr_P[\calE] -\Pr_Q[\calE]| \ge 1-TV(P,Q)\ge \frac12.
    \]
    Using the fact that \(\Theta\) is the uniform distribution over \(\{0,1\}^n\),
    \begin{align*}
        \Pr[i,j \mbox{ inverted in }\sigma^t | \theta'=v] & = \tfrac14\Pr\bigl[\calE \bigm| \theta_i=1,\theta_{j}=0 , \theta'=v \bigr]
        + \tfrac14\Pr\bigl[\neg \calE \bigm| \theta_i=0,\theta_{j}=1 , \theta'=v \bigr] \\
        & = \frac14 \cdot \left( \Pr_P[\calE] + \Pr_Q[\neg \calE] \right) \,\,\ge\,\,\frac18.
    \end{align*}
    As this holds for every \(v\in\{0,1\}^{n-2}\), the law of total probability now yields \eqref{eq:LB-kl-arg}.
\end{proof}

\subsection*{AI Disclosure}
The main ideas for both the algorithm and lower bound were developed by the authors.
Our initial analysis of the algorithm gave an \(\widetilde O(n\sqrt{T})\) regret bound.
We then used AI (ChatGPT 6.0 Astra) to improve the regret bound to \(\widetilde O(\sqrt{n T})\); we simplified/rewrote the proof ourselves.
AI was also used for routine copyediting and typesetting figures.
The exposition is our own, and the authors are responsible for all the proofs.

{\small \bibliography{ref}
\bibliographystyle{plainnat}
}
\end{document}

%% file: header.tex
\usepackage{amsmath,amssymb,amsthm}
\usepackage{mathtools}
\usepackage{bm}
\usepackage{dsfont}

\usepackage{algorithm}
\usepackage[noend]{algpseudocode}

\usepackage{xcolor}
\usepackage{caption}
\usepackage{tikz}
\usetikzlibrary{patterns}

\usepackage[round,semicolon,authoryear]{natbib}
\usepackage{hyperref}
\usepackage[capitalize,noabbrev]{cleveref}

\usepackage[letterpaper,margin=1in]{geometry}

\definecolor{mydarkblue}{rgb}{0,0.08,0.45}
\hypersetup{
    pdftitle={Semi-Bandit Learning for k-of-n Sequential Testing},
    pdfborder=0 0 0,
    pdfpagemode=UseNone,
    colorlinks=true,
    linkcolor=mydarkblue,
    citecolor=mydarkblue,
    filecolor=mydarkblue,
    urlcolor=mydarkblue,
}

\theoremstyle{plain}
\newtheorem{theorem}{Theorem}[section]
\newtheorem{lemma}[theorem]{Lemma}

\theoremstyle{definition}
\newtheorem{definition}{Definition}[section]
\newtheorem{example}{Example}[section]

\DeclarePairedDelimiter\abs{\lvert}{\rvert}
\makeatletter
\let\oldabs\abs
\def\abs{\@ifstar{\oldabs}{\oldabs*}}
\makeatother

\newcommand{\E}{\mathbb{E}}
\renewcommand{\H}{\mathcal{H}}
\renewcommand{\vec}{\bm}
\newcommand{\one}{\mathds{1}}
\newcommand{\kb}{\overline{k}}
\newcommand{\calA}{\mathcal{A}}
\newcommand{\calE}{\mathcal{E}}
\newcommand{\calG}{\mathcal{G}}
\newcommand{\bern}{\mathtt{Bern}}
\newcommand{\OPT}{\mathtt{OPT}}
\newcommand{\kofn}{\(k\)-of-\(n\)}
\newcommand{\kofnpdf}{\texorpdfstring{\kofn}{k-of-n}}

\newcommand{\swUV}{\tikz[baseline=0.2ex]{\fill[blue!12] (0,0) rectangle (3.2ex,1.8ex); \fill[pattern=dots,pattern color=blue!60!black] (0,0) rectangle (3.2ex,1.8ex); \draw (0,0) rectangle (3.2ex,1.8ex);}}
\newcommand{\swV}{\tikz[baseline=0.2ex]{\fill[orange!30] (0,0) rectangle (3.2ex,1.8ex); \fill[pattern=north east lines,pattern color=orange!60!black] (0,0) rectangle (3.2ex,1.8ex); \draw (0,0) rectangle (3.2ex,1.8ex);}}